%% file: main.tex
\documentclass[11pt,a4paper, copyright]{google}

\usepackage{microtype}
\usepackage{graphicx}
\usepackage{subcaption}
\usepackage{booktabs} 
\usepackage{bbm}
\usepackage[authoryear, sort&compress, round]{natbib}

\usepackage{url}
\usepackage[
  breaklinks,
  colorlinks,
  linkcolor=violet,
  urlcolor=violet,
  citecolor=purple
]{hyperref}
\definecolor{myblue}{rgb}{0.21,0.49,0.74}

\usepackage{amsmath}
\usepackage{amssymb}
\usepackage{mathtools}
\usepackage{amsthm}

\theoremstyle{plain}

\theoremstyle{definition}

\theoremstyle{remark}

\usepackage[textsize=tiny]{todonotes}

\usepackage[capitalize,noabbrev]{cleveref}

\def\*#1{\mathbf{#1}}
\definecolor{lightblue}{RGB}{230,240,255}

\uselogo{}

\input{preamble}

\definecolor{cvprblue}{rgb}{0.21,0.49,0.74}
\usepackage{multirow}
\usepackage{makecell}

\usepackage{colortbl}

\title{Hierarchical Capability Diagnosis: Threshold-Free Diagnosis of Multimodal LLMs from a Single Image}

\author{
\centering
{\bfseries
Bhrij Patel\textsuperscript{1},
Soumya Suvra Ghosal\textsuperscript{2},
Ramasuri Narayanam\textsuperscript{2}, \\
{\textbf{Ananya Sai}\textsuperscript{2}}, 
{\textbf{Soumyabrata Pal}\textsuperscript{2}}
\par
}

{\small\normalfont\mdseries
\begin{tabular}{c}
\textsuperscript{1}University of Maryland, College Park \quad
\textsuperscript{2}Adobe Research 
\end{tabular}
\par}
}

\begin{document}

\begin{abstract}

We propose Hierarchical Capability Diagnosis (HCD), a novel exploration strategy for diagnosing the visual question answering (VQA) capabilities of multimodal large language models (MLLMs). Given an image and a target MLLM, and with no labeled data, practitioners need to know which questions a target model answers reliably, which only sometimes, and which never. We formalize this problem as \emph{capability--reward discovery}. It differs from failure discovery, which searches for questions the target gets wrong at one fixed cutoff, by seeking diverse capabilities at every reward level, so the findings do not depend on a chosen threshold. To measure it, we introduce the Reward-Integrated Vendi Score (RIVS), which scores the diversity of the capabilities in the questions found within reward windows, integrated over the whole reward range. To maximize RIVS, HCD grows a tree of capabilities, i.e., the skills a question requires such as counting or reading small text, and uses the target's rewards (how often it answers correctly) to decide which capability to explore next. Under an equal token budget, we compare HCD with baselines that use prompt optimization, embedding-based, and flat capability structure baselines. Across $10$ datasets and three target MLLMs (Qwen-3.5-4B and InternVL3-1B, InternVL3-2B), HCD consistently achieves greater RIVS over baseline strategies, avoiding capability mode collapse in generated questions.

\textbf{Project Page}: \url{https://bridge00.github.io/hcd/} 

\end{abstract}
\maketitle


\section{Introduction}
\label{sec:intro}

Multimodal large language models (MLLMs) support visual question answering (VQA) across diverse domains, including documents, infographics, remote sensing, and charts~\citep{docvqa2026,mathew2022infographicvqa,lobry2020rsvqa,masry2022chartqa}. Deploying these models requires understanding the conditions under which their predictions are reliable. Although established benchmarks \citep{Yue2024CVPR,lu2024mathvista,zhang2025mmerealworld} provide standardized measures of performance, aggregate accuracy offers limited insight into the specific visual capabilities on which a target model succeeds or fails \citep{jain2026discovering}. Moreover, a fixed collection of evaluation questions may leave weaknesses relevant to a particular model or application unexplored \citep{li2025autobencher,zou2025dynamath}. These limitations motivate evaluation methods that actively generate questions to characterize the behavior of a target model.

A natural approach is to search for questions that expose model failures~\citep{jain2026discovering, liu2026differences, zeng2025evaltree, gupta2026craft, hao2026failure, Chen_2026_CVPR, bao2024autobench, Xie_Cheng_Zhang_Cai_Hu_Xie_Li_2025}. Existing methods pursue this objective through signals such as low reward~\citep{jain2026discovering} or disagreement with a reference model~\citep{kulikov2026autodata,liu2026differences}. However, concentrating on a particular failure signal does not necessarily characterize the broader range of model behavior. In particular, the level of reliability required for deployment varies across applications: a question answered correctly in $70\%$ of repeated attempts may satisfy one application's requirements while falling below another's. An audit that explores performance across reward levels can support such application-specific thresholds after exploration, rather than committing to a single threshold during question generation. This requires discovering questions spanning reliable success, intermittent failure, and consistent failure.

Also, coverage across reward levels does not by itself ensure capability diversity.
A generated question bank may span multiple reward levels while repeatedly testing the same underlying capability, motivating explicit attention to diversity~\citep{jain2026discovering, huang2026r}. For example, numerous questions about small-text recognition may expose variations of one weakness while leaving counting or spatial reasoning unexplored. Prior work on capability-based evaluation provides an interpretable representation of such distinctions by identifying the skills required to answer evaluation questions~\citep{jo2025position,arda2026skilleval,zeng2025evaltree,gupta2026craft}. These approaches motivate assessing diversity in terms of required capabilities, beyond differences in question wording. However, approaches that derive capability profiles from existing evaluation sets presuppose a collection of questions to analyze. In a \emph{cold-start} audit, representative user questions and observed failure traces are unavailable, and no application-specific capability taxonomy is supplied. The questions and the capabilities they probe must therefore be discovered jointly.

These challenges motivate a central question: \emph{Given an image and access to a fixed target model, how can we generate verifiable questions that cover diverse capabilities across model performance levels under a limited exploration budget?} We formalize this problem as \textbf{capability--reward discovery} for VQA. The objective is to construct a question bank that jointly covers the capabilities required by image-grounded questions and the target model's rewards on those questions. The target model remains unchanged throughout exploration, and the goal is to characterize its behavior without requiring an initial question bank or a predefined capability taxonomy.

Evaluating this objective requires a measure that accounts for both capability diversity and performance coverage. We introduce the \textbf{Reward-Integrated Vendi Score (RIVS)}, which computes the Vendi Score~\citep{vendiscore} of question capability vectors within reward bands and integrates over band position. RIVS thus measures capability diversity throughout the reward range, rather than only among questions selected by a particular failure threshold. Unlike measures of question-level semantic diversity~\citep{huang2026r,jain2026discovering,liu2026spade}, it explicitly relates diversity in required capabilities to target-model performance.

To address capability--reward discovery, we propose \textbf{Hierarchical Capability Diagnosis (HCD)}, an adaptive exploration method that constructs a capability tree. HCD iteratively generates questions targeting selected capabilities and uses an auxiliary solver's reasoning to identify the capabilities required to answer them. These capabilities are incorporated into the tree as child nodes. A node-selection policy determines how the exploration budget is allocated across the hierarchy. Our main contributions are:
\begin{itemize}
    \item \textbf{Problem formulation.} We formulate capability--reward discovery for cold-start VQA auditing, jointly targeting capability diversity and coverage across target-model performance levels without an initial question bank or a fixed capability taxonomy.
    \item \textbf{Evaluation metric.} We introduce RIVS to measure capability diversity across reward levels, compare it with alternative diversity measures, and analyze its sensitivity to capability extraction and merging.
    \item \textbf{Exploration method.} We develop HCD, a threshold-free, adaptive capability exploration, and show that it achieves higher RIVS than baseline discovery methods.
\end{itemize}

\section{Related Works}

\paragraph{Synthetic Data and Failure Generation.}
Most work in synthetic data generation focuses on producing data for benchmarking \citep{bao2024autobench, perez-etal-2023-discovering} and downstream fine-tuning \citep{hao2026failure, kulikov2026autodata, yu2025cot, liu2026differences} or jointly generating data while iteratively updating the solver \citep{li2026mm, liu2026spade, huang2026r, yue2026dr}. Other work uses seed data to bias hard-example generation toward subdomains with observed failures \citep{hu2025quest}. In contrast, we consider a fixed solver and seek to discover diverse failure modes independent of the observed failure rate within a domain. Notably, these methods require seed data exhibiting observed failures to steer generation, whereas our method instead discovers failure modes from a cold start, with little to no initial data. \citet{jain2026discovering} and \citet{liu2026differences} use Reinforcement Learning fine-tuning to generate hard visual question-answering examples from a cold start. \citet{huang2026probellm} use Monte-Carlo Tree Search to efficiently find failure modes. Whereas these approaches directly optimize the generator toward solver failures or reference model disagreements, our HCD method aims to generate a diverse set of question capabilities given any performance level.

\paragraph{Capability Diagnosis and Weakness Profiling.}
Prior work on diagnosing foundation models has extracted natural-language descriptions of the capabilities required by individual tasks and subsequently identified which capabilities correlate with low model performance. EvalTree \citep{zeng2025evaltree} extracts capabilities from prompts and organizes them into a hierarchical capability tree, while CRAFT \citep{gupta2026craft} uses hand-crafted natural-language rubrics together with prompts to extract capabilities. Both then profile model weaknesses over the extracted capabilities and demonstrate benefits from fine-tuning on data generated from the resulting weakness profiles. \citet{gupta2025unsupervised} learns failure taxonomies from offline robotic deployment logs. FailureAtlas \citep{Chen_2026_CVPR} studies Text-to-Image models and uses structured tree search to profile weaknesses over a combinatorial space of entities and attributes. These approaches infer capability or failure structure from an existing dataset or predefined search space; our setting instead requires the capability space itself to be continually discovered through generated interactions with the solver. Our HCD method continually discovers a failure threshold-agnostic, reusable capability tree from zero data by iteratively exploring nodes and expanding the tree using newly extracted capabilities based on the target model's performance on questions. While prior work examines capability discovery with solver performance \citep{lu2025automated, afkanpour2025automated, huang2026probellm}, we formalize the task with an optimization objective that focuses on diversity and provide a novel metric to measure a method's performance towards the objective.

\section{Problem Formulation and Task Overview}


\paragraph{Practitioner's setting.} Given an image $i$, let $\pi_s(\cdot\mid q,i)$ denote a fixed target MLLM that produces an answer $o$ to a question $q$. A practitioner specifies a reward function $J(q,i,o)\in[0,1]$, with larger values indicating better performance, and a validity function $v(q,i)\in\{0,1\}$ that identifies well-posed, image-grounded questions admissible for the application. We consider a \emph{cold-start} setting: no initial question bank, target-model response traces, or capability taxonomy is supplied for the image. The target model, reward function, and validity criterion remain fixed throughout exploration.



\paragraph{Target-model performance.}
For each valid question, we draw $K$ independent responses from $\pi_s$ and aggregate their rewards using a fixed function $\rho:[0,1]^K\rightarrow[0,1]$:
\begin{equation}
\begin{aligned}
    o_k &\overset{\mathrm{i.i.d.}}{\sim}\pi_s(\cdot\mid q,i),
    \qquad k=1,\ldots,K,\\
    \widehat r(q,i)
    &=\rho\!\left(J(q,i,o_1),\ldots,J(q,i,o_K)\right).
\end{aligned}
\label{eq:aggregate_reward}
\end{equation}
For example, $\rho$ may return the mean or minimum reward across responses. With binary correctness rewards and mean aggregation, $\widehat r(q,i)$ is the empirical success rate. We use this aggregate to characterize difficulty relative to the target model: lower reward indicates greater difficulty under the chosen evaluation criterion. A reward interval $\mathcal I=[\ell,u]\subseteq[0,1]$ specifies a performance range of interest. We hold $\pi_s$, $J$, $K$, and $\rho$ fixed across methods and intervals, and suppress the image argument when it is unambiguous. All interval assignments use the observed aggregate $\widehat r(q)$.

\paragraph{Capability representation.}
Following capability-based evaluation and the Q-matrix representation used in cognitive diagnosis~\citep{gupta2026craft,zeng2025evaltree,arda2026skilleval,jo2025position}, we describe a question by the capabilities required to answer it successfully under $J$. For a vocabulary $\mathcal C=\{c_1,\ldots,c_M\}$, let $\mathbf c_q\in\{0,1\}^{M}$ be its capability vector, with $c_{q,j}=1$ if the question is annotated as requiring $c_j$. The Q-matrix $\mathbf Q(\mathcal D)$ stacks these vectors for a question collection $\mathcal D$. These annotations describe capability requirements of the task; they do not directly estimate the target model's mastery of individual capabilities. Questions with identical capability vectors may consequently have different rewards.
Unlike conventional diagnosis from an existing evaluation set, our setting requires discovering both questions and their associated capabilities during exploration. We seek diversity among the resulting capability profiles. Let $\mathrm{Div}(\mathbf Q)$ denote a diversity measure computed on the distinct rows of $\mathbf Q$, with $\mathrm{Div}(\emptyset)=0$. Deduplication is performed within the collection being evaluated, so each represented capability profile receives equal weight regardless of its frequency. Section~\ref{sec:eval} specifies the diversity measure and the shared representation used for comparisons across methods.

\paragraph{Capability--reward discovery.}
We consider an exploration strategy $\mathsf A$ that generates and evaluates candidate questions under a token budget $B_{\mathrm{exp}}$. Given the resulting question collection $\mathcal D$, we define the subset of valid questions whose observed rewards lie in an interval $\mathcal I$ as
\begin{equation}
    \mathcal D_{\mathcal I}
    =
    \left\{
    q\in\mathcal D:
    v(q,i)=1,\ \widehat r(q)\in\mathcal I
    \right\}.
    \label{eq:interval_questions}
\end{equation}
Let $\mathfrak I=\{[\ell,u]:0\leq\ell\leq u\leq1\}$ denote the space of reward intervals, and let $P_{\mathcal I}$ be a specified probability distribution over $\mathfrak I$. Our objective is to maximize the expected capability diversity across these intervals while respecting the exploration budget:
\begin{equation}
\begin{aligned}
    \mathsf A^\star\in
    \underset{\mathsf A}{\arg\max}\quad&
    \mathbb E_{\mathsf A}
    \left[
    \mathbb E_{\mathcal I\sim P_{\mathcal I}}
    \left[
    \mathrm{Div}\!\left(\mathbf Q(\mathcal D_{\mathcal I})\right)
    \right]
    \right]\\
    \text{subject to}\quad&
    \operatorname{Cost}_{\mathrm{exp}}(\mathsf A)
    \leq B_{\mathrm{exp}}
    \quad\text{on every run}.
\end{aligned}
\label{eq:problem_formulation}
\end{equation}
The outer expectation accounts for randomness in question generation, target-model responses, and any stochastic validation or capability annotation performed during exploration. We use $P_{\mathcal I}$ to specify the relative importance of different reward intervals and hold this distribution fixed across methods. Concentrating all probability mass on a single interval recovers the objective for a specific performance range. In Section~\ref{sec:eval}, we instantiate two interval distributions that evaluate capability diversity across multiple reward ranges using the same generated question bank.
We define $\operatorname{Cost}_{\mathrm{exp}}$ as the total number of model tokens consumed by capability proposal, question generation, validation, target-model rollouts, auxiliary-solver reasoning, and capability extraction. Invalid questions consume budget without contributing to the objective. Valid questions contribute only to intervals containing their observed rewards. 
While prior work \citep{afkanpour2025automated} has examined estimating solver reward over capability, we are the first to emphasize the diversity of capability combinations and formalize this capability-reward discovery task as an optimization problem.

\begin{figure*}
    \centering
    \includegraphics[width=\linewidth]{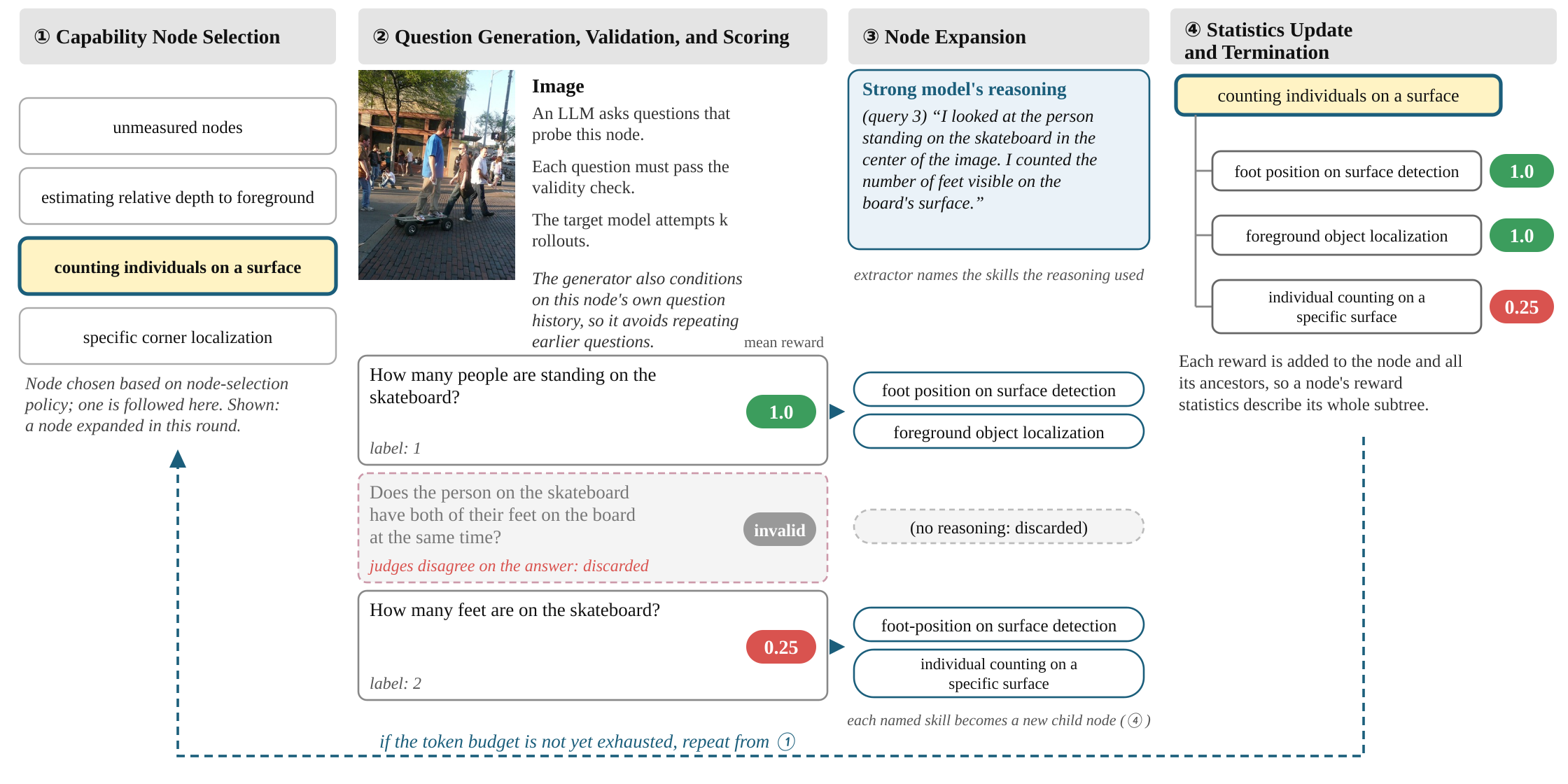}
    \caption{\textbf{Overview of Hierarchical Capability Diagnosis.} HCD builds a capability tree by iteratively selecting nodes with a selection policy $\pi_{\text{node}}$. After selecting a capability, the question generator $G$ generates distinct questions based on the image. The questions are passed through a validity function $v$, and valid questions are solved by both $\pi_s$ and a strong solver. Capability labels are then extracted from strong solver traces and are incorporated into the tree as child nodes.}
    \label{fig:method_overview}
\end{figure*}

\section{Evaluation: Reward-Integrated Vendi Score}
\label{sec:eval}

We evaluate generated question banks by their capability diversity across target-model performance levels under a common exploration budget. We introduce the \textbf{Reward-Integrated Vendi Score (RIVS)} to instantiate Equation~\ref{eq:problem_formulation} by aggregating capability diversity over a specified distribution of reward intervals.

\paragraph{Shared evaluation vocabulary.}
To ensure a common representation across methods, we pool the valid questions generated for each image and use an MLLM to identify the capabilities required to answer them. We merge semantically equivalent capability labels to construct a shared evaluation vocabulary $\mathcal C_{\mathrm{eval}}$. For large vocabularies, we first merge labels within chunks and then consolidate the resulting labels in a second pass. We map all question annotations to this vocabulary before constructing each method's Q-matrix. This procedure yields a shared evaluation representation that is independent of the capability labels used internally by individual exploration strategies.

\paragraph{Vendi Score in capability space.}
We measure capability diversity using the Vendi Score~\citep{vendiscore}. Prior work applies this measure to semantic representations of generated data~\citep{liu2026spade,jain2026discovering, su2026measuring}. We instead apply it to binary capability vectors to capture variation in the requirements of generated questions.

For a question collection $\mathcal D$, let $\mathbf u_1,\ldots,\mathbf u_n$ denote the distinct rows of its Q-matrix over $\mathcal C_{\mathrm{eval}}$. Given a fixed, nonnegative, positive semidefinite kernel $\kappa$ satisfying $\kappa(\mathbf u,\mathbf u)=1$, we construct the similarity matrix $\mathbf S\in\mathbb R^{n\times n}$ as
\begin{equation}
    S_{ab}
    =
    \kappa(\mathbf u_a,\mathbf u_b),
    \qquad a,b\in\{1,\ldots,n\}.
\end{equation}
Let $\lambda_1,\ldots,\lambda_n$ denote the eigenvalues of $\mathbf S/n$. We define the capability-space Vendi Score as
\begin{equation}
    \mathrm{VS}(\mathcal D)
    =
    \exp\!\left(
    -\sum_{a=1}^{n}\lambda_a\log\lambda_a
    \right),
    \label{eq:capability_vendi}
\end{equation}
with $0\log0=0$ and $\mathrm{VS}(\emptyset)=0$. For a nonempty collection, the score satisfies $1\leq\mathrm{VS}(\mathcal D)\leq n$. It equals $1$ when the collection contains a single capability profile and reaches $n$ when all distinct profiles have zero pairwise similarity under $\kappa$. We therefore interpret the score as the effective number of distinguishable capability profiles under the chosen kernel.


\input{main_table}

\begin{table*}[t]
\centering
\caption{(a) $K$-ablation: APO vs.\ HCD with Qwen3.5-4B (b) Tree-depth ablation ($d\in\{3,5,7\}$; Qwen3.5-4B; mean$\pm$std over 10 images, 1.5M-token budget, 4 evaluators). $d=5$ values differ from those in Table \ref{tab:main_combined} due to different \(\mathcal C_{\mathrm{eval}}\)}
\begin{subtable}[t]{0.52\textwidth}
\centering\small\setlength{\tabcolsep}{3pt}
\begin{tabular}{llcccc}
\toprule
 & & \multicolumn{2}{c}{AI2D} & \multicolumn{2}{c}{WikiArt} \\
\cmidrule(lr){3-4}\cmidrule(lr){5-6}
Metric & Method & $K$=6 & $K$=10 & $K$=6 & $K$=10 \\
\midrule
WRIVS$\uparrow$ & APO & 9.8{\scriptsize$\pm$2.8} & 8.0{\scriptsize$\pm$2.1} & 7.6{\scriptsize$\pm$1.8} & 7.3{\scriptsize$\pm$1.8} \\
\rowcolor{gray!15}  & HCD (Ours) & 10.7{\scriptsize$\pm$2.1} & 8.9{\scriptsize$\pm$1.0} & 10.4{\scriptsize$\pm$3.0} & 9.9{\scriptsize$\pm$2.6} \\
\addlinespace
ZRIVS$\uparrow$ & APO & 12.4{\scriptsize$\pm$3.4} & 10.0{\scriptsize$\pm$2.5} & 9.0{\scriptsize$\pm$2.7} & 8.9{\scriptsize$\pm$2.9} \\
\rowcolor{gray!15}  & HCD (Ours) & 12.3{\scriptsize$\pm$3.1} & 10.4{\scriptsize$\pm$1.3} & 12.5{\scriptsize$\pm$4.6} & 11.9{\scriptsize$\pm$3.8} \\
\bottomrule
\end{tabular}
\label{tab:k_ablation}
\end{subtable}
\hfill
\begin{subtable}[t]{0.44\textwidth}
\centering\small\setlength{\tabcolsep}{3pt}
\resizebox{\columnwidth}{!}{\begin{tabular}{lccc|ccc}
\toprule
 & \multicolumn{3}{c}{ChartQA} & \multicolumn{3}{c}{DocVQA} \\
\cmidrule(lr){2-4}\cmidrule(lr){5-7}
Metric & $d{=}3$ & $d{=}5$ & $d{=}7$ & $d{=}3$ & $d{=}5$ & $d{=}7$ \\
\midrule
WRIVS$\uparrow$ & 7.7{\scriptsize$\pm$1.4} & 7.8{\scriptsize$\pm$1.8} & 8.2{\scriptsize$\pm$1.7} & 8.7{\scriptsize$\pm$2.7} & 7.9{\scriptsize$\pm$2.8} & 9.8{\scriptsize$\pm$2.6} \\
ZRIVS$\uparrow$ & 10.1{\scriptsize$\pm$2.3} & 10.5{\scriptsize$\pm$2.5} & 11.1{\scriptsize$\pm$2.6} & 12.0{\scriptsize$\pm$4.8} & 10.7{\scriptsize$\pm$4.4} & 13.4{\scriptsize$\pm$4.1} \\
\# CV$\uparrow$ & 109{\scriptsize$\pm$10} & 111{\scriptsize$\pm$19} & 119{\scriptsize$\pm$18} & 104{\scriptsize$\pm$35} & 98{\scriptsize$\pm$27} & 122{\scriptsize$\pm$16} \\
\bottomrule
\end{tabular}}
\label{tab:depth_ablation}
\end{subtable}
\label{tab:k_depth_combined}
\end{table*}

\paragraph{Integration over reward intervals.}
For a question bank $\mathcal D$ and reward interval $\mathcal I$, we define $V_{\mathcal D}(\mathcal I)= \mathrm{VS}(\mathcal D_{\mathcal I})$ where $\mathcal D_{\mathcal I}$ contains the valid questions whose observed rewards lie in $\mathcal I$, as defined in Equation~\ref{eq:interval_questions}. We deduplicate capability vectors after filtering by validity and reward interval. Consequently, questions with the same capability profile can contribute to different intervals when their observed rewards differ. We define the general RIVS objective as
\begin{equation}
    \mathrm{RIVS}_{P_{\mathcal I}}(\mathcal D)
    =
    \mathbb E_{\mathcal I\sim P_{\mathcal I}}
    \left[
    V_{\mathcal D}(\mathcal I)
    \right].
    \label{eq:rivs_general}
\end{equation}
We instantiate this objective using two interval distributions that capture complementary evaluation priorities.

\paragraph{Window RIVS.}
To measure capability diversity within reward bands of a fixed width $w\in(0,1)$, we draw the lower endpoint $\ell$ uniformly from $[0,1-w]$. We define the resulting \textbf{Window RIVS (WRIVS)} as
\begin{equation}
    \mathrm{WRIVS}_w(\mathcal D)
    =
    \frac{1}{1-w}
    \int_0^{1-w}
    V_{\mathcal D}([\ell,\ell+w])\,d\ell.
    \label{eq:wrivs}
\end{equation}
The window width $w$ determines the reward resolution at which we evaluate capability diversity.

We compute this integral exactly by exploiting its piecewise-constant integrand. Window membership changes only when $\ell$ crosses a value $\widehat r(q)$ or $\widehat r(q)-w$ within $[0,1-w]$. Let $0=b_0<\cdots<b_L=1-w$ denote the sorted distinct breakpoints, including the integration boundaries. Choosing any $m_j\in(b_{j-1},b_j)$ gives
\begin{equation}
    \mathrm{WRIVS}_w(\mathcal D)
    =
    \frac{1}{1-w}
    \sum_{j=1}^{L}
    (b_j-b_{j-1})
    V_{\mathcal D}([m_j,m_j+w]).
    \label{eq:wrivs_exact}
\end{equation}
This expression avoids numerical discretization of the reward axis. For $w=1$, we separately define
$\mathrm{WRIVS}_1(\mathcal D)=V_{\mathcal D}([0,1])$.


\paragraph{Zero-Anchored RIVS.}
To evaluate capability diversity below varying reward thresholds, we draw $\tau$ uniformly from $[0,1]$ and consider the interval $[0,\tau]$. We define the resulting \textbf{Zero-Anchored RIVS (ZRIVS)} as
\begin{equation}
    \mathrm{ZRIVS}(\mathcal D)
    =
    \int_0^1
    V_{\mathcal D}([0,\tau])\,d\tau.
    \label{eq:zrivs}
\end{equation}
We again compute the integral exactly using the observed rewards as breakpoints. Let $a_1<\cdots<a_m$ denote the distinct rewards of valid questions, and set $a_{m+1}=1$. For a nonempty valid question bank, we obtain
\begin{equation}
    \mathrm{ZRIVS}(\mathcal D)
    =
    \sum_{j=1}^{m}
    (a_{j+1}-a_j)
    V_{\mathcal D}([0,a_j]).
    \label{eq:zrivs_exact}
\end{equation}
We assign a score of zero when the question bank contains no valid questions. Through these two variants, we evaluate capability diversity at different performance ranges and granularities. WRIVS averages diversity within moving reward bands, while ZRIVS emphasizes low-reward questions by including them across a larger range of thresholds. Both variants evaluate a generated question bank without requiring a single failure threshold to be selected before exploration. Within each interval, deduplication prevents repeated instances of an existing capability profile from changing its diversity score. These repetitions still consume exploration budget, although questions sharing a profile can expand reward coverage when they populate previously uncovered intervals.

\section{Our Approach: Hierarchical Capability Diagnosis}
\label{sec:method}

\paragraph{Overview.}
We propose \textbf{Hierarchical Capability Diagnosis (HCD)}, an adaptive exploration strategy that organizes discovered capabilities into a hierarchy. We progressively explore capabilities through question generation, target-model evaluation, and capability extraction from an auxiliary solver's reasoning. Figure~\ref{fig:method_overview} provides an overview of the procedure. 

\paragraph{Initialization.}
We initialize the hierarchy by prompting an MLLM to propose an initial set of distinct capabilities relevant to the input image. We add these capabilities as children of a root node representing VQA. We then iteratively select nodes, generate and evaluate questions, and expand the hierarchy with newly discovered capabilities.

\paragraph{Capability node selection.}
For each node $z$, we maintain a set $S(z)$ of evaluated questions associated with the node or its descendants. We count each question once within this set and denote its size by $t_z = |S(z)|$. Each question $q \in S(z)$ has an observed aggregate target-model reward $\hat{r}(q)$, allowing us to characterize the model's performance on questions associated with the capability represented by $z$. At each iteration, a node-selection policy $\pi_{\text{node}}$ determines which capabilities to explore next using the accumulated question and reward information. We allow selection of both internal nodes and leaves below the maximum tree depth $d$, enabling exploration to previously tested capabilities. We evaluate different node-selection policies in Section \ref{sec:experimental_setup}.

\paragraph{Question generation, validation, and scoring.}
For each selected node, we provide a question-generator MLLM $G$ with the image, capability description, position in the tree, and previously generated questions associated with that node. We prompt $G$ to generate multiple questions targeting the capability and use the question history to discourage repetition. We evaluate each candidate using the validity function $v$ and discard invalid questions. For every valid question, we obtain $K$ responses from the target model and compute the aggregate reward $\widehat r(q)$ using the function $\rho$.

\paragraph{Node expansion.}
We obtain a reasoning trace for each valid question from a strong auxiliary solver. We then prompt an extractor MLLM to identify one or two concise capability labels from this trace and incorporate them as child nodes. These reasoning-derived annotations estimate the capabilities exercised by the generated question and supplement the capability initially specified to the generator. We use them to guide subsequent exploration. The parent-child relationships reflect the process through which capabilities are discovered, rather than necessarily representing strict semantic specialization. For evaluation, we instead use the shared post-hoc annotations described in Section~\ref{sec:eval}. 

\paragraph{Statistics update and termination.}
We associate each evaluated question with its selected node and the child nodes. We propagate its reward to the corresponding ancestors and update their statistics. Each question contributes at most once to any node, including when multiple assigned capability labels share an ancestor. Each node therefore summarizes the observed reward distribution across its entire subtree. We repeat node selection, question generation, and capability refinement while respecting the exploration budget. Upon termination, we return the accumulated valid questions together with their aggregate rewards and discovered capability annotations.

\paragraph{Note.}The capabilities maintained in HCD's exploration hierarchy are distinct from the shared evaluation vocabulary \(\mathcal C_{\mathrm{eval}}\), which is constructed post hoc across methods.

\section{Experimental Setup and Results}
\label{sec:experimental_setup}

\paragraph{VQA setup.}
Given an image $i$, we run each exploration method under a fixed token budget $B_{\mathrm{exp}}$. We account for all input and output tokens consumed during exploration, including calls to the question generator, target model, auxiliary solvers, and other method-specific components. Unless otherwise specified, we set $B_{\mathrm{exp}}$ to $1.5$ million tokens per image.

\paragraph{Validation and reward computation.}
We apply the same validation procedure $v$ to all methods. Following \citet{liu2026differences}, we retain a generated question when two strong models agree on its answer. We use their agreed-upon answer as the reference label for evaluating target-model responses. To assess the reliability of this procedure, \textbf{we additionally conduct a human audit of a subset of generated questions and report the results in the supplementary material.} The reward $J$ is computed by normalized exact-string match between the target’s answer and the label; if that fails (and neither answer is empty), a judge LLM is asked (text-only, no image) whether the two answers are semantically equivalent, and that verdict decides the match.

\paragraph{HCD Implementation.} 
For most experiments, we set the maximum tree depth to $d=5$ and use a variance-guided node-selection policy. Each node $z$ is assigned a priority equal to the empirical variance of the target-model rewards over questions in $S(z)$, as defined in Section~5. Nodes with fewer than two evaluated questions receive the maximum priority of $1/4$ to encourage initial exploration. At each iteration, we select the highest-priority eligible nodes (those below depth $d$) for parallel expansion, breaking ties in favor of nodes with fewer observations.

\paragraph{Baselines.}
We introduce several baselines to compare against HCD. All baselines share the same question-generator backbone, validity function $v$, reward function $J$, and budget $B_{\text{exp}}$. They differ in how they represent exploration history and select subsequent questions.

\noindent\textbf{1) Random:} generates questions without performance feedback or an explicit capability representation. At each iteration, we provide the generator with previously generated questions and instruct it to produce a different question. When the history exceeds the context limit, we retain the most recent questions. \textbf{2) Analysis-Prompt Optimization (APO):} revolves around system prompt optimization and textual feedback \citep{yuksekgonul2025optimizing, kulikov2026autodata}. APO uses the question generator's system prompt to maintain information across iterations. An analyst model examines the questions, strong-model answers, target-model responses, and rewards to summarize conditions associated with success and failure. An updater then revises the generator's instructions using this analysis.  \textbf{3) Flat Capability Exploration (FCE):} a planner MLLM examines the bank of generated questions, extracted capabilities, reward observations, and recent changes in RIVS computed from the internal representation. It then proposes a capability or capability combination to explore. A separate generator produces a corresponding question, after which the extractor annotates the capabilities from that question and strong solver trace like in our HCD. \textbf{4) Embedding-Similarity Diagnosis (ESD).}
We adapt an embedding-based novelty search procedure of Automated Capability Diagnosis~\citep{lu2025automated} to our setting. ESD maintains an archive of accepted valid questions and randomly selects an archived question as an anchor. We retrieve its nearest neighbors using embedding similarity and provide the anchor and retrieved questions to the generator to guide the next proposal. An auxiliary model compares the proposed question with its nearest archived neighbors and rejects questions judged to be duplicates before querying the target model. 

\paragraph{Datasets.}
We sample $10$ images per dataset to evaluate exploration across diverse visual domains. Our evaluation includes AI2D~\citep{kembhavi2016diagram},  ChartQA~\citep{masry2022chartqa}, DocVQA~\citep{docvqa2026}, TextVQA ~\citep{singh2019towards}, WikiArt ~\citep{mohammad-kiritchenko-2018-wikiart}, COCO~\citep{lin2014microsoft}, InfographicVQA~\citep{mathew2022infographicvqa},  and RSVQA~\citep{lobry2020rsvqa}, VCR \citep{zellers2019vcr}, ScreenQA \citep{hsiao2025screenqa}.

\paragraph{Evaluation metrics.}
For each method, we report \textbf{WRIVS}, \textbf{ZRIVS}, and \textbf{\#CV}, the number of distinct capability vectors in the generated question bank, $\mathrm{\#CV}(\mathcal D) =\left|\left\{\mathbf c_q : q\in\mathcal D\right\}
\right|.$ We set the WRIVS width $w =\frac{1}{K}$. Unless otherwise specified, we use $K=4$ target-model rollouts per question. We use cosine similarity as the capability kernel $\kappa$ and report additional results using Jaccard similarity in the supplementary material. For each dataset, we report the mean and standard deviation across the $10$ sampled images. We separate the capability annotation used for evaluation from the annotation procedures used internally by HCD and FCE. Evaluation extractors receive only the generated question, its image, and its reference answer. They do not receive the strong-solver reasoning traces used during exploration. We therefore evaluate all methods through a shared post-hoc capability annotation set \(\mathcal C_{\mathrm{eval}}\) rather than reusing their internal capability representations.

\paragraph{Model backbones and compute.}
We use \textit{Qwen-3.5-4B} for exploration components other than the target and strong solvers, including question generation, capability extraction, and planning where applicable. We evaluate target-model configurations using \textit{Qwen-3.5-4B}, \textit{InternVL3-1B}, and \textit{InternVL3-2B}. For question validation, we use \textit{Qwen3.5-35B-A3B-GPTQ-Int4} and \textit{gemma-4-12B-it} as the two strong solvers. We also use \textit{Qwen3.5-35B-A3B-GPTQ-Int4} to generate the reasoning traces used for capability extraction during exploration. For post-hoc evaluation, we use an ensemble of capability extractors distinct from the exploration backbone, comprising \textit{InternVL3-8B-hf}, \textit{gemma-4-26B-A4B-it}, \textit{gemma-4-E4B-it}, and \textit{Qwen3.5-9B}. For text-embedding, we use \textit{sentence-transformers/all-MiniLM-L6-v2}. We conduct exploration runs on two NVIDIA A6000 GPUs or four NVIDIA A5000 GPUs. Each evaluation extractor uses one or two NVIDIA A5000 or A4000 GPUs.

\begin{figure}
    \centering
    \includegraphics[width=0.6\columnwidth]{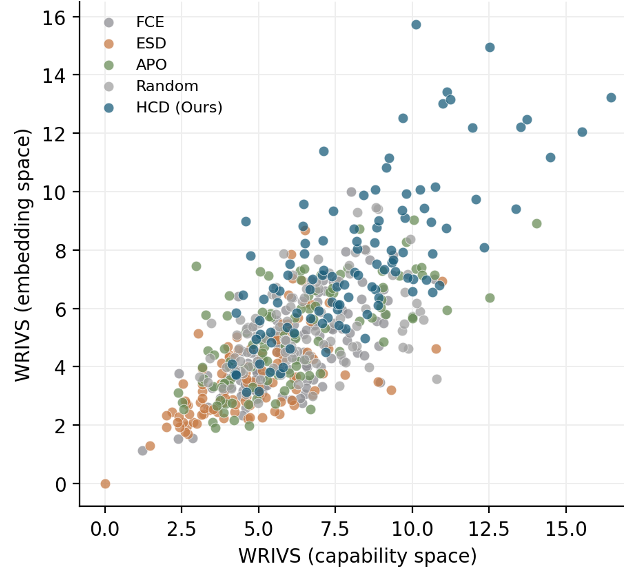}
    \caption{\textbf{WRIVS in capability space vs. embedding space}, pooled over each (image, method) pair in Table \ref{tab:main_combined} ($n=550)$; the two distinct diversity signals correlate strongly (r=0.73, p$<$0.01).}
    \label{fig:corr}
\end{figure}



\begin{table}[t]
\centering\small\setlength{\tabcolsep}{6pt}
\caption{Node-selection ablation: variance-guided (default), random, and UCB1 node priority (InternVL3-1B, WikiArt, 10 images, 1.5M-token budget, averaged over 4 evaluators). Variance values differ from those in Table \ref{tab:main_combined} due to different \(\mathcal C_{\mathrm{eval}}\).}
\label{tab:selection_ablation}
\begin{tabular}{lccc}
\toprule
Metric & Variance & Uniform & UCB1 \\
\midrule
WRIVS$\uparrow$ & 6.7$\pm$2.5 & 7.7$\pm$2.0 & 7.2$\pm$1.0 \\
ZRIVS$\uparrow$ & 12.9$\pm$5.3 & 14.0$\pm$3.6 & 13.7$\pm$1.9 \\
\# CV$\uparrow$ & 63.1$\pm$14.7 & 65.7$\pm$15.7 & 64.7$\pm$14.0 \\
\bottomrule
\end{tabular}
\end{table}

\begin{table}[t]
\centering\small
\caption{Solver fine-tuning external validation: held-out accuracy after GRPO fine-tuning on each arm's generated questions (Base = no fine-tuning). Best per column in bold.}
\label{tab:solverft_subset}
\resizebox{0.8\columnwidth}{!}{\begin{tabular}{lccccc}
\toprule
Method & \makecell{ChartQA} & \makecell{ChartQA\\(InternVL3-1B)} & \makecell{DocVQA} & \makecell{InfographicVQA} & \makecell{ScreenQA} \\
\midrule
Base & 77.3 & 34.4 & 82.0 & 31.9 & 68.8 \\
APO & 79.5 & 37.1 & 81.8 & 33.3 & 70.7 \\
\rowcolor{gray!15} HCD (Ours) & \textbf{80.2} & \textbf{39.2} & \textbf{84.8} & \textbf{34.6} & \textbf{70.9} \\
\bottomrule
\end{tabular}}
\end{table}

\paragraph{Main Results.} In Table \ref{tab:main_combined}, HCD consistently outperforms baselines across models and datasets due to avoiding capability-mode collapse. We provide case studies and qualitative analysis in the supplementary. To address the cross-image standard deviation, Table \ref{tab:paired_stats} reports the paired per-image difference (HCD $-$ baseline) rather than comparing unpaired means, which cancels that image-to-image variance and isolates whether HCD wins consistently on the same images each baseline is evaluated on. For every (metric, baseline) pair across all three target models, HCD’s win rate is at or above 60\%, typically 80--100\%, and the Wilcoxon signed-rank test rejects the null of no systematic difference at $p < 0.05$ in all but one cell and at $p<0.01$ nearly everywhere else. This result confirms the gains in Table~\ref{tab:main_combined} are not an artifact of a few images. Furthermore, to validate our capability-extracted Vendi Score evaluation, Figure ~\ref{fig:corr} shows that WRIVS using MLLM-extracted vectors strongly correlates with WRIVS using question embeddings Vendi Score \citep{su2026measuring, liu2026spade, jain2026discovering}, and HCD method generally has higher semantic diversity than baselines.

\paragraph{Ablations.} 
We ablate three aspects of HCD using the same four-evaluator protocol as Table~\ref{tab:main_combined}. \textbf{Rollout count.} We compare HCD with APO using $K\in\{6,10\}$ target-model rollouts per question (Table~\ref{tab:k_depth_combined}(a)). HCD outperforms APO in seven of eight comparisons, suggesting its advantage is robust to changes in $K$. \textbf{Tree depth.} Varying $d\in\{3,5,7\}$ (Table~\ref{tab:k_depth_combined}(b)) generally improves capability diversity with greater depth, although the trend is not strictly monotonic. \textbf{Node selection $\pi_{\text{node}}$.} In Table~\ref{tab:selection_ablation}, uniform-random and Upper-Confidence Bound (UCB) node selection both perform slightly better than our default variance-guided selection policy. This result suggests that reward variance alone is an imperfect selection criterion, while the comparable performance across policies indicates that HCD supports different exploration strategies.

\paragraph{External Validation: Reinforcement Learning Fine-tuning.} For a dataset and method pair, we take all valid questions generated across all ten images and fine-tune $\pi_s$ on them with Group Relative Policy Optimization \citep{deepseek-math} with $K=4$ rollouts. We then sampled $1000$ held-out questions from the same dataset that use none of the $10$ images used during exploration. More details on training can be found in the supplementary. We report in Table \ref{tab:solverft_subset} the pass@1 performance between 1) the base model, 2) a model fine-tuned on HCD-generated questions, and 3) a model fine-tuned on APO-generated questions. The base model used for each dataset corresponds to the dataset-model pairing in Table \ref{tab:main_combined}, except for ChartQA and InternVL3-1B, where we use the data generated for Qwen3.5-4B to show generalizability to unseen $\pi_s$. HCD-generated data leads to higher pass@1.


\section{Conclusion, Limitations, Future Work}

In this work, we formalize the problem of discovering diverse capability requirements over an arbitrary reward range for flexible MLLM diagnosis on VQA tasks. We use the concept of a Cognitive Diagnosis Model to develop our problem objective in finding a set of queries that induces a Q-matrix with maximum diversity under a given token budget. We then introduce the Reward-Integrated Vendi Score (RIVS) to directly measure the capability requirement diversity in a set of queries. To address RIVS, we propose Hierarchical Capability Diagnosis (HCD) to iteratively generate questions and use target solver feedback to build a capability tree. Our exploration operates on one static image at a time; future work could extend the setting to multi-image, video-based, or multi-turn tasks. Further work could extend this task to videos. Additionally, further work could aim to provide principled discovery methods with theoretical guarantees.  



{
    \small
    \bibliographystyle{ieeenat_fullname}
    \bibliography{main}
}


\input{sec/X_suppl}

\end{document}

%% file: preamble.tex
\usepackage{listings}
\usepackage{xcolor}
\usepackage[most]{tcolorbox}



%% file: main_table.tex
\begin{table*}[t]
\centering\scriptsize\setlength{\tabcolsep}{2.5pt}
\caption{Main results across all 3 target models (mean $\pm$ std over 10 images). Equal 1.5M-token budget per arm; higher is better, best per column in bold.}
\label{tab:main_combined}
\resizebox{\textwidth}{!}{\begin{tabular}{lcccccccccccccc}
\toprule
 & \multicolumn{6}{c}{Qwen3.5-4B} & \multicolumn{4}{c}{InternVL3-1B} & \multicolumn{4}{c}{InternVL3-2B} \\
\cmidrule(lr){2-7}\cmidrule(lr){8-11}\cmidrule(lr){12-15}
Method & AI2D & ChartQA & DocVQA & TextVQA & WikiArt & \textbf{Avg} & RSVQA & WikiArt & VCR & \textbf{Avg} & COCO & InfographicVQA & ScreenQA & \textbf{Avg} \\
\midrule
\multicolumn{15}{l}{\textit{WRIVS$\uparrow$}} \\
FCE & 7.3$\pm$0.8 & 6.0$\pm$0.9 & 5.7$\pm$2.2 & 6.3$\pm$1.0 & 7.8$\pm$1.3 & 6.6 & 5.8$\pm$2.1 & 4.3$\pm$0.9 & 6.7$\pm$2.0 & 5.6 & 5.9$\pm$1.9 & 5.2$\pm$1.5 & 6.2$\pm$1.4 & 5.8 \\
ESD & 7.3$\pm$2.2 & 4.9$\pm$1.0 & 5.7$\pm$1.6 & 5.3$\pm$1.2 & 4.4$\pm$0.7 & 5.5 & 2.9$\pm$1.1 & 2.7$\pm$1.1 & 4.5$\pm$1.8 & 3.4 & 4.2$\pm$1.0 & 4.9$\pm$1.4 & 5.2$\pm$1.3 & 4.8 \\
APO & 8.6$\pm$3.0 & 5.2$\pm$1.1 & 6.6$\pm$2.5 & 4.9$\pm$1.8 & 6.5$\pm$2.1 & 6.4 & 7.6$\pm$1.5 & 4.4$\pm$1.5 & 6.6$\pm$2.0 & 6.2 & 6.1$\pm$2.3 & 4.2$\pm$0.7 & 6.2$\pm$1.5 & 5.5 \\
Random & 8.6$\pm$1.5 & 6.6$\pm$1.2 & 7.1$\pm$1.7 & 6.5$\pm$1.5 & 6.7$\pm$1.5 & 7.1 & 6.3$\pm$1.9 & 4.1$\pm$0.6 & 6.3$\pm$1.9 & 5.6 & 5.5$\pm$1.6 & 6.0$\pm$1.2 & 7.3$\pm$0.9 & 6.3 \\
\rowcolor{gray!15} HCD (Ours) & \textbf{9.2$\pm$1.8} & \textbf{7.4$\pm$1.6} & \textbf{7.9$\pm$2.6} & \textbf{6.6$\pm$1.7} & \textbf{8.7$\pm$2.5} & \textbf{8.0} & \textbf{9.6$\pm$2.6} & \textbf{6.2$\pm$1.5} & \textbf{10.8$\pm$3.2} & \textbf{8.8} & \textbf{7.8$\pm$2.6} & \textbf{7.8$\pm$1.8} & \textbf{8.2$\pm$2.2} & \textbf{7.9} \\
\midrule
\multicolumn{15}{l}{\textit{ZRIVS$\uparrow$}} \\
FCE & 9.2$\pm$1.1 & 8.1$\pm$0.9 & 7.5$\pm$3.7 & 7.8$\pm$1.4 & 9.9$\pm$2.3 & 8.5 & 8.3$\pm$2.6 & 8.9$\pm$1.5 & 11.1$\pm$3.3 & 9.4 & 10.3$\pm$3.3 & 9.8$\pm$2.8 & 10.2$\pm$2.0 & 10.1 \\
ESD & 10.3$\pm$2.9 & 6.8$\pm$1.3 & 8.3$\pm$3.1 & 7.2$\pm$1.8 & 5.5$\pm$1.0 & 7.6 & 4.7$\pm$1.5 & 5.2$\pm$2.1 & 7.7$\pm$3.0 & 5.9 & 6.7$\pm$1.4 & 10.4$\pm$4.2 & 9.3$\pm$2.6 & 8.8 \\
APO & 11.0$\pm$4.1 & 7.1$\pm$1.6 & 9.3$\pm$3.9 & 6.1$\pm$2.4 & 7.8$\pm$2.8 & 8.2 & 10.1$\pm$1.9 & 7.5$\pm$2.5 & 10.3$\pm$3.0 & 9.3 & 9.3$\pm$3.4 & 9.3$\pm$1.6 & 9.7$\pm$2.1 & 9.4 \\
Random & \textbf{11.6$\pm$1.9} & 8.7$\pm$1.9 & 9.6$\pm$3.3 & \textbf{8.4$\pm$2.2} & 8.5$\pm$2.7 & 9.4 & 9.4$\pm$3.0 & 8.3$\pm$0.9 & 10.6$\pm$3.5 & 9.5 & 9.6$\pm$3.5 & 12.4$\pm$3.5 & 12.1$\pm$1.4 & 11.4 \\
\rowcolor{gray!15} HCD (Ours) & 11.1$\pm$2.3 & \textbf{10.0$\pm$2.4} & \textbf{10.8$\pm$4.2} & 8.1$\pm$2.5 & \textbf{10.5$\pm$3.8} & \textbf{10.1} & \textbf{13.6$\pm$4.1} & \textbf{11.3$\pm$3.1} & \textbf{17.4$\pm$5.4} & \textbf{14.1} & \textbf{12.4$\pm$3.5} & \textbf{15.3$\pm$3.8} & \textbf{13.0$\pm$3.5} & \textbf{13.6} \\
\midrule
\multicolumn{15}{l}{\textit{\#CV$\uparrow$}} \\
FCE & 84.8$\pm$20.5 & 73.0$\pm$9.4 & 61.0$\pm$17.6 & 68.9$\pm$11.2 & 84.3$\pm$10.0 & 74.4 & 79.5$\pm$19.4 & 44.6$\pm$7.5 & 67.8$\pm$21.1 & 63.9 & 63.4$\pm$26.7 & 53.7$\pm$12.6 & 68.5$\pm$12.4 & 61.9 \\
ESD & 84.9$\pm$41.6 & 45.9$\pm$11.7 & 54.5$\pm$18.9 & 54.7$\pm$14.3 & 40.2$\pm$9.1 & 56.0 & 33.5$\pm$12.8 & 26.5$\pm$10.2 & 47.9$\pm$25.5 & 36.0 & 44.9$\pm$13.6 & 56.3$\pm$16.5 & 54.2$\pm$14.4 & 51.8 \\
APO & \textbf{126.5$\pm$61.1} & 57.0$\pm$12.3 & 82.8$\pm$30.2 & 62.3$\pm$28.6 & 93.3$\pm$30.5 & 84.4 & 121.7$\pm$23.5 & 49.4$\pm$21.0 & 79.6$\pm$25.4 & 83.5 & 72.5$\pm$36.0 & 54.2$\pm$16.2 & 76.0$\pm$14.0 & 67.6 \\
Random & 104.7$\pm$27.1 & 75.0$\pm$10.7 & 81.2$\pm$18.0 & 71.9$\pm$16.6 & 77.6$\pm$12.1 & 82.1 & 82.8$\pm$19.7 & 48.0$\pm$5.5 & 71.5$\pm$18.8 & 67.4 & 65.5$\pm$25.3 & 69.5$\pm$14.1 & 80.2$\pm$10.0 & 71.7 \\
\rowcolor{gray!15} HCD (Ours) & 126.3$\pm$28.5 & \textbf{104.8$\pm$15.1} & \textbf{100.3$\pm$24.9} & \textbf{90.4$\pm$26.0} & \textbf{118.1$\pm$27.4} & \textbf{108.0} & \textbf{146.2$\pm$32.1} & \textbf{60.5$\pm$11.3} & \textbf{114.0$\pm$28.8} & \textbf{106.9} & \textbf{90.0$\pm$47.0} & \textbf{97.6$\pm$15.6} & \textbf{107.2$\pm$18.5} & \textbf{98.3} \\
\bottomrule
\end{tabular}}
\end{table*}

\begin{table}[t]
\centering\small\setlength{\tabcolsep}{4pt}
\caption{Paired comparison of HCD against each baseline: per-image difference (HCD $-$ baseline), win rate (fraction of images where HCD $>$ baseline), and a Wilcoxon signed-rank $p$-value.}
\label{tab:paired_stats}
\resizebox{\columnwidth}{!}{\begin{tabular}{llccc|ccc|ccc}
\toprule
 & & \multicolumn{3}{c}{Qwen3.5-4B ($n$=50)} & \multicolumn{3}{c}{InternVL3-1B ($n$=30)} & \multicolumn{3}{c}{InternVL3-2B ($n$=30)} \\
\cmidrule(lr){3-5}\cmidrule(lr){6-8}\cmidrule(lr){9-11}
Metric & Baseline & $\Delta$ & Win\% & $p$ & $\Delta$ & Win\% & $p$ & $\Delta$ & Win\% & $p$ \\
\midrule
WRIVS$\uparrow$ & FCE & +1.3 & 74\% & \textbf{$<$0.01} & +3.2 & 93\% & \textbf{$<$0.01} & +2.2 & 93\% & \textbf{$<$0.01} \\
 & ESD & +2.5 & 88\% & \textbf{$<$0.01} & +5.4 & 100\% & \textbf{$<$0.01} & +3.2 & 93\% & \textbf{$<$0.01} \\
 & APO & +1.6 & 80\% & \textbf{$<$0.01} & +2.7 & 90\% & \textbf{$<$0.01} & +2.4 & 93\% & \textbf{$<$0.01} \\
 & Random & +0.9 & 64\% & \textbf{$<$0.01} & +3.2 & 93\% & \textbf{$<$0.01} & +1.7 & 90\% & \textbf{$<$0.01} \\
\addlinespace
ZRIVS$\uparrow$ & FCE & +1.6 & 76\% & \textbf{$<$0.01} & +4.7 & 90\% & \textbf{$<$0.01} & +3.5 & 87\% & \textbf{$<$0.01} \\
 & ESD & +2.5 & 84\% & \textbf{$<$0.01} & +8.2 & 100\% & \textbf{$<$0.01} & +4.8 & 93\% & \textbf{$<$0.01} \\
 & APO & +1.9 & 74\% & \textbf{$<$0.01} & +4.8 & 83\% & \textbf{$<$0.01} & +4.2 & 87\% & \textbf{$<$0.01} \\
 & Random & +0.8 & 60\% & \textbf{0.05} & +4.7 & 87\% & \textbf{$<$0.01} & +2.2 & 77\% & \textbf{$<$0.01} \\
\bottomrule
\end{tabular}}
\end{table}

%% file: sec/X_suppl.tex
\lstdefinestyle{promptstyle}{
  basicstyle=\ttfamily\small,
  breaklines=true,
  breakatwhitespace=false,
  columns=fullflexible,
  keepspaces=true,
  showstringspaces=false,
  language={}, 
  escapeinside={(*@}{@*)}
}

\newtcblisting[auto counter, number within=section]{promptbox}[2][]{%
  enhanced,
  breakable,
  listing only,
  listing engine=listings,
  listing options={style=promptstyle},
  colback=gray!3,
  colframe=black!35,
  boxrule=0.3pt,
  sharp corners,
  left=1em, right=1em, top=0.6em, bottom=0.6em,
  title={~\thetcbcounter: #2},
  fonttitle=\bfseries,
  coltitle=black,
  attach boxed title to top left={yshift=-2mm, xshift=1mm},
  boxed title style={colback=white, sharp corners, boxrule=0pt},
  borderline west={2pt}{0pt}{blue!65!black},
  #1
}

\clearpage
\setcounter{page}{1}



\section{Case Studies}\label{sec:qual_examples}

\begin{figure}[!ht]
\centering
\begin{subfigure}{0.48\textwidth}
\centering
\includegraphics[width=\linewidth]{figures/chartqa_2153.jpg}
\caption{A bar chart of games played by ten baseball players.}
\label{fig:qual_chartqa}
\end{subfigure}
\hfill
\begin{subfigure}{0.48\textwidth}
\centering
\includegraphics[width=\linewidth]{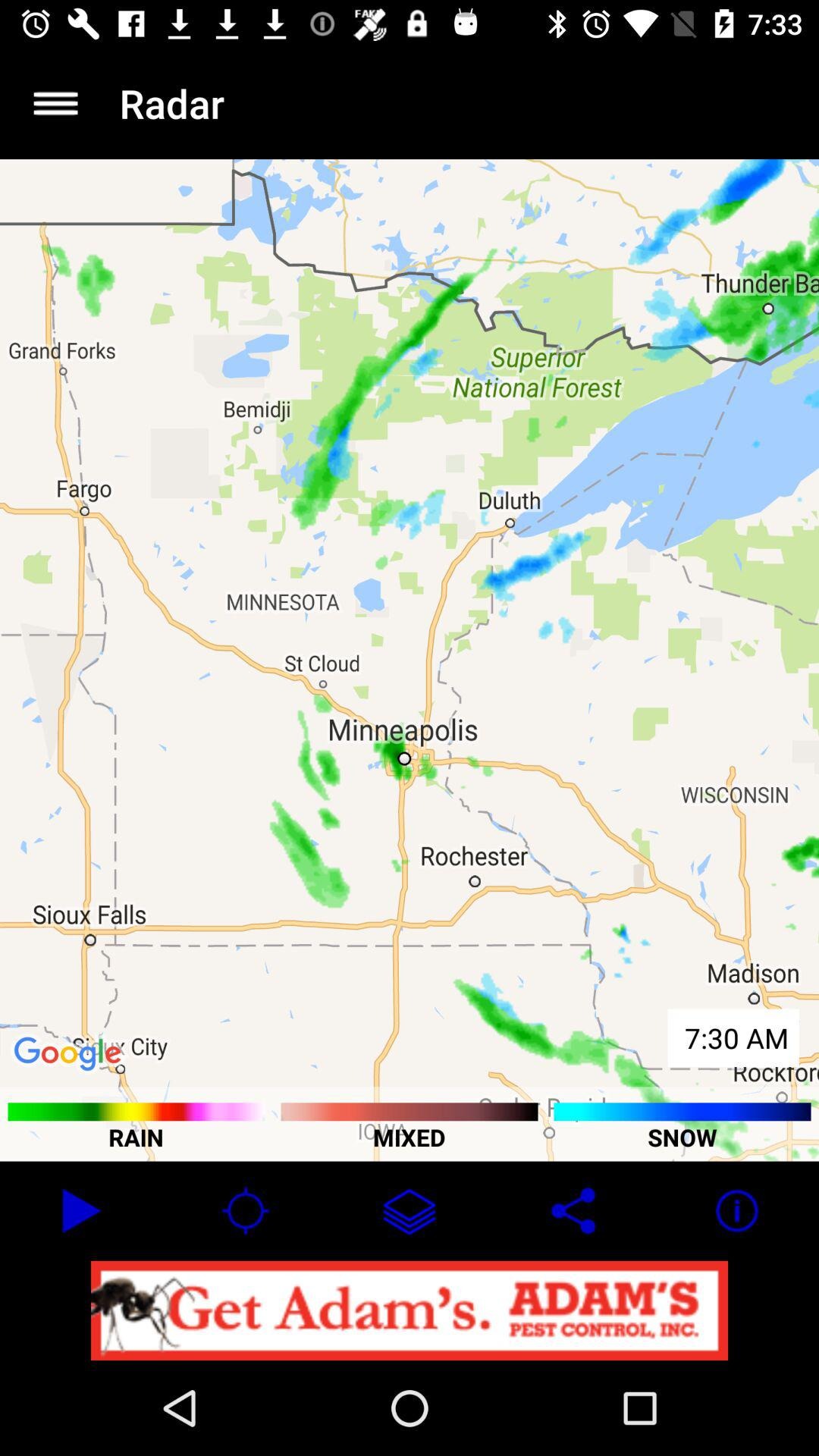}
\caption{A weather-radar screenshot.}
\label{fig:qual_screenqa}
\end{subfigure}
\caption{Two example images used for exploration experimentation.}
\label{fig:qual_examples}
\end{figure}

We provide example questions and extracted capabilities between HCD and APO for two images in Figure \ref{fig:qual_examples}. For each image and method, we give a low-reward, mid-reward, and high-reward question and the accompanying capabilities extracted by Qwen-3.5-9B.

\paragraph{Figure \ref{fig:qual_chartqa}.} HCD's low-reward question needs \textit{numerical calculation and text extraction}
(\textit{``What is the arithmetic mean between the start and end values shown on the horizontal axis?''}); its mid-reward
question instead needs \textit{reading comprehension and spatial orientation} (\textit{``What character sequence appears
at the far right end of the horizontal axis label?''}); its high-reward question needs \textit{text localization}
(\textit{``What text appears underneath the horizontal axis?''}). APO's three questions, one from each tier, are built
from the same \textit{label reading + numerical extraction + value comparison} triple throughout, with only the arithmetic
chain changing: \textit{``...minus the number of games played by the player whose game count is exactly 1,098''} (low),
\textit{``...the player whose name contains `Vinny' but has a game count strictly less than 1,200''} (mid),
\textit{``...the player whose total is closest to 1,150 without exceeding it''} (high). The reward spread comes from
varying how hard the arithmetic is, not from testing a different skill.

\paragraph{Figure \ref{fig:qual_screenqa}.} HCD's low-reward question needs \textit{color identification and legend interpretation}
(\textit{``What weather condition corresponds to the color blue on the radar map?''}); its mid-reward question instead
needs \textit{counting and feature identification} (\textit{``How many geometric shape icons are located in the bottom
bar between the play button and the share icon?''}); its high-reward question needs only \textit{spatial localization and
text identification} (\textit{``What time is shown in the white box in the bottom-right corner of the map?''}). APO's
three questions are all built from the same \textit{spatial localization + text identification} pair, differing only in
which labeled object is named: \textit{``...the geographic region located at Row 1, Column 1 of the map''} (low),
\textit{``...the weather category located at the far right end of the horizontal color scale bar''} (mid),
\textit{``...the header located in the top-left corner of the screen''} (high). One skill combination with difficulty coming
only from which object is harder to locate.

\section{Additional Analysis of Main Results and Additional Results on New Datasets}

Table \ref{tab:wilcoxon_extractor} provides the Wilcoxon score per evaluator extractor used in Table \ref{tab:main_combined}, showing that across extractor models, HCD has a large win rate over all baselines in paired comparisons. Table \ref{tab:jaccard} provides the results of Table \ref{tab:main_combined} again but instead of cosine similarity for the RIVS $\kappa$, we use Jaccard Similarity. We see that HCD still outperforms baseline methods even across different similarity kernels. Table \ref{tab:new_datasets} provides additional results on 5 new datasets with Qwen-3.5-4B as the target model, showing stronger support for our HCD method than baseline exploration methods.

\section{GRPO Training for External Validation Assessment}

For each data collection strategy, we use all valid questions it generated within the 1.5M-token budget as training data, pooled over the ten evaluation images of the dataset; the pool is not matched in size across methods (e.g., on ChartQA: HCD 2,707, FCE 1,995, APO 1,653, Random 1,689, ESD 949 questions). We use each generated question once (1 epoch) in order of decreasing initial target $\pi_s$ average reward $\rho$, from easy to hard. We fine-tune the target model with GRPO and LoRA, with a rank of 16. For each question, the solver $\pi_s$ samples a group of 4 answers (temperature 1.0, at most 32 new tokens).

\section{Human Audit}

We sampled 200 questions generated by HCD from our main experiment and manually inspected the questions and the solvability. From our two human, independent auditors, we see that in Table \ref{tab:human_audit}, 65\% of questions were valid. Using strong ensemble validation models would lead to stronger validation performance. The same validity function $v$ was used across all exploration methods during comparison.

\begin{table}[t]
\centering
\caption{Human audit of 200 questions accepted by the validity function $v$ used in Table \ref{tab:main_combined}. }
\label{tab:human_audit}
\begin{tabular}{lcc}
\toprule
Label & Count & \% \\
\midrule
Valid & 130 & 65 \\
Ambiguous & 32 & 16 \\
Unanswerable & 24 & 12 \\
Reference wrong & 14 & 7 \\
\end{tabular}
\end{table}

\section{Threshold-Specific versus Threshold-Agnostic Exploration}

To show the advantage of threshold-agnostic exploration, we compare our HCD, variance-guided selection method to an aggregate of the threshold-specific variations of HCD. Each variant targets a specific reward window (e.g., 0 to 0.25). The priority selection policy chooses capabilities closer to or in that band. Because we set rollouts $K=4$, we run 4 different threshold-specific exploration runs, each targeting a different reward interval. We then aggregate the resulting questions from all runs and compare to our threshold-agnostic run. For fair comparison, we run each of the threshold-specific runs for 375,000 tokens for a total of 1.5 million, equal to our budget for threshold-agnostic. Table \ref{tab:band_efficiency} shows the results where our threshold-agnostic run beats the aggregate threshold-specific.

\section{RL Baselines}
Inspired by \citet{jain2026discovering}, we provide an additional RL baseline based on semantic diversity. We fine-tune the generator based on the semantic diversity of valid questions generated during exploration. Originally, \citet{jain2026discovering} has a strict solver-reward threshold as part of the generator's training reward. We provide two variations for better point of comparison: 1) no-thresh: we remove any solver reward threshold entirely; and 2) thresh-conditioned: we input into the generator the target solver reward range we want. We see in Table \ref{tab:rlft_vs_hcd} that our HCD method still generates more diverse questions across reward intervals than these RL baselines.

\section{Overall Domain Ablations.} 
\begin{figure}
    \centering
    \includegraphics[width=\columnwidth]{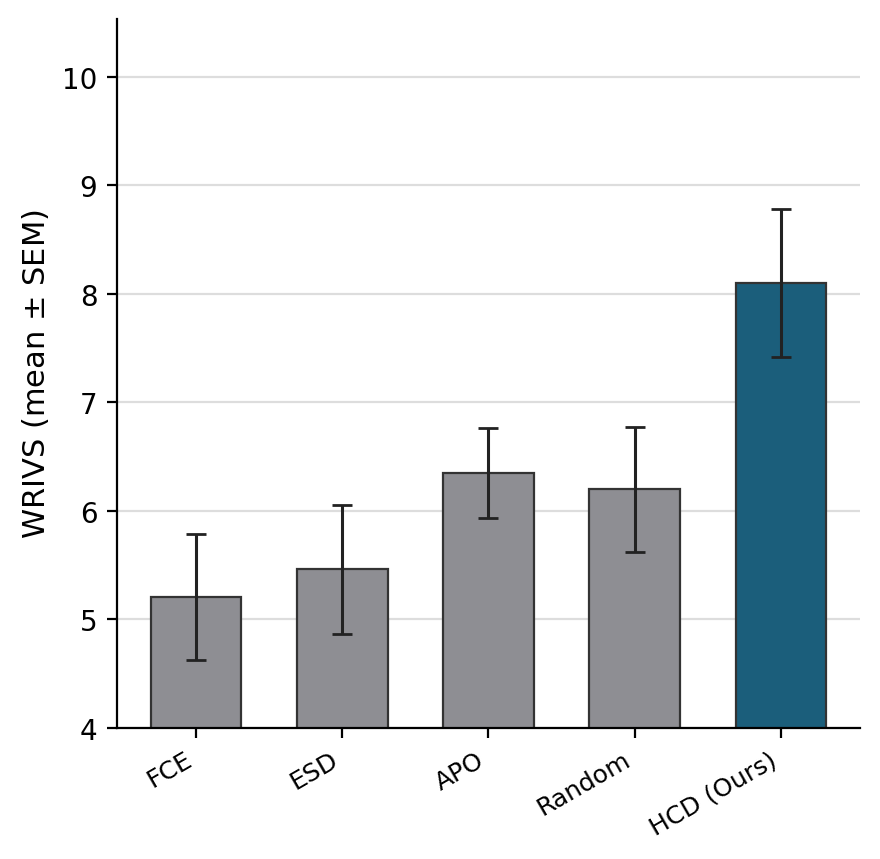}
    \caption{Overall Domain Ablation.}
    \label{fig:domain_ablation}
\end{figure}

Using VCR \cite{zellers2019vcr} dataset, instead of specifying ``VQA'' as the overall domain task, we specify the VQA for ``semantic understanding'' as the root domain problem. Figure \ref{fig:domain_ablation} shows that HCD can still generate a higher WRIVS over baselines.

\section{Subjective VQA Tasks.} We compare APO and HCD on subjective VQA tasks. The generator will generate queries such as ``Describe the atmosphere of the scene by weaving together a narrative about the passage of time...'' For validation $v$, we only ask the strong models (\textit{Qwen3.5-35B-A3B (GPTQ Int4) and Gemma-4-12B (fp8)} if the query is grounded in the image. If they both say yes, then the question is valid. For reward function $J$, we ask the same strong models to rate it from 0-100\footnote{to fit our problem formulation, we can normalize this score to fit the reward interval between 0 and 1, inclusive.}. Since this reward is continuous, we experiment with using worst-of-$K$ as the reward aggregation function $\rho$. We see that in Table \ref{tab:subjective} HCD outperforms APO even in this subjective task on WikiArt images.

\begin{table}
\centering\small
\caption{Subjective VQA on WikiArt (Qwen3.5-4B target; $\rho$ = worst of $K{=}4$ judge ratings). Mean $\pm$ std over 3 images, cosine kernel, $w{=}0.25$, mean over 3 extractors (Qwen3.5-9B, Gemma-4-E4B, Gemma-4-26B-A4B).}
\label{tab:subjective}
\begin{tabular}{lcccc}
\toprule
Method & WRIVS & ZRIVS  \\
\midrule
APO & 8.1$\pm$1.3 & 13.7$\pm$2.3 \\
HCD (Ours) & \textbf{8.8$\pm$1.6} & \textbf{15.3$\pm$3.3}  \\
\bottomrule
\end{tabular}
\end{table}

\begin{table*}
\centering\small\setlength{\tabcolsep}{3pt}
\caption{Paired comparison of HCD against each baseline, separately for each capability extractor, pooled over all 110 images: mean per-image difference (HCD $-$ baseline), win rate, and Wilcoxon signed-rank $p$-value (cosine kernel).}
\label{tab:wilcoxon_extractor}
\begin{tabular}{llcccc}
\toprule
Metric & Baseline & Qwen3.5-9B & InternVL3-8B & Gemma-4-E4B & Gemma-4-26B-A4B \\
\midrule
WRIVS$\uparrow$ & FCE & +1.5 / 78\% / \textbf{$<$0.001} & +1.8 / 79\% / \textbf{$<$0.001} & +3.2 / 85\% / \textbf{$<$0.001} & +1.8 / 83\% / \textbf{$<$0.001} \\
 & ESD & +2.3 / 83\% / \textbf{$<$0.001} & +3.0 / 92\% / \textbf{$<$0.001} & +5.5 / 95\% / \textbf{$<$0.001} & +3.0 / 90\% / \textbf{$<$0.001} \\
 & APO & +1.5 / 79\% / \textbf{$<$0.001} & +1.9 / 81\% / \textbf{$<$0.001} & +3.1 / 85\% / \textbf{$<$0.001} & +2.0 / 83\% / \textbf{$<$0.001} \\
 & Random & +1.2 / 68\% / \textbf{$<$0.001} & +1.8 / 84\% / \textbf{$<$0.001} & +2.6 / 80\% / \textbf{$<$0.001} & +1.3 / 73\% / \textbf{$<$0.001} \\
\addlinespace
ZRIVS$\uparrow$ & FCE & +1.9 / 74\% / \textbf{$<$0.001} & +2.4 / 78\% / \textbf{$<$0.001} & +5.3 / 83\% / \textbf{$<$0.001} & +2.3 / 77\% / \textbf{$<$0.001} \\
 & ESD & +2.7 / 75\% / \textbf{$<$0.001} & +3.9 / 87\% / \textbf{$<$0.001} & +8.4 / 92\% / \textbf{$<$0.001} & +3.8 / 89\% / \textbf{$<$0.001} \\
 & APO & +2.3 / 71\% / \textbf{$<$0.001} & +2.9 / 76\% / \textbf{$<$0.001} & +5.3 / 85\% / \textbf{$<$0.001} & +2.7 / 80\% / \textbf{$<$0.001} \\
 & Random & +1.4 / 64\% / \textbf{0.002} & +2.4 / 73\% / \textbf{$<$0.001} & +3.8 / 70\% / \textbf{$<$0.001} & +1.4 / 68\% / \textbf{$<$0.001} \\
\bottomrule
\end{tabular}
\end{table*}

\begin{table*}
\centering\scriptsize\setlength{\tabcolsep}{2pt}
\caption{Main results with the Jaccard kernel in place of cosine (mean $\pm$ std over 10 images per dataset, averaged over the four extractors; 1.5M-token budget; best per column in bold).}
\label{tab:jaccard}
\resizebox{\textwidth}{!}{\begin{tabular}{lcccccccccccccc}
\toprule
 & \multicolumn{6}{c}{Qwen3.5-4B} & \multicolumn{4}{c}{InternVL3-1B} & \multicolumn{4}{c}{InternVL3-2B} \\
\cmidrule(lr){2-7}\cmidrule(lr){8-11}\cmidrule(lr){12-15}
Method & AI2D & ChartQA & DocVQA & TextVQA & WikiArt & \textbf{Avg} & RSVQA & WikiArt & VCR & \textbf{Avg} & COCO & InfographicVQA & ScreenQA & \textbf{Avg} \\
\midrule
\multicolumn{15}{l}{\textit{WRIVS$\uparrow$ (Jaccard)}} \\
FCE & 11.0$\pm$1.5 & 8.6$\pm$1.4 & 7.8$\pm$3.2 & 8.9$\pm$1.7 & 11.7$\pm$1.7 & 9.6 & 8.7$\pm$3.2 & 6.0$\pm$1.3 & 9.5$\pm$3.1 & 8.1 & 8.5$\pm$3.1 & 7.0$\pm$2.0 & 9.0$\pm$2.1 & 8.2 \\
ESD & 11.0$\pm$3.8 & 6.9$\pm$1.6 & 7.9$\pm$2.4 & 7.6$\pm$1.7 & 6.1$\pm$1.1 & 7.9 & 4.2$\pm$1.6 & 3.7$\pm$1.5 & 6.5$\pm$3.0 & 4.8 & 6.0$\pm$1.6 & 7.1$\pm$2.1 & 7.4$\pm$2.0 & 6.8 \\
APO & 14.1$\pm$5.7 & 7.4$\pm$1.7 & 9.6$\pm$3.8 & 7.1$\pm$3.0 & 10.5$\pm$3.6 & 9.7 & 12.8$\pm$2.6 & 6.4$\pm$2.5 & 9.9$\pm$3.1 & 9.7 & 9.3$\pm$4.1 & 5.9$\pm$1.1 & 9.4$\pm$2.5 & 8.2 \\
Random & 13.2$\pm$2.6 & 9.9$\pm$1.9 & 10.3$\pm$2.6 & 9.7$\pm$2.2 & 10.2$\pm$2.1 & 10.7 & 9.8$\pm$2.8 & 6.0$\pm$0.7 & 9.2$\pm$2.8 & 8.3 & 8.1$\pm$2.9 & 8.6$\pm$1.8 & 10.7$\pm$1.2 & 9.2 \\
\rowcolor{gray!15} HCD (Ours) & \textbf{14.9$\pm$3.1} & \textbf{11.0$\pm$2.5} & \textbf{11.9$\pm$4.2} & \textbf{10.1$\pm$2.8} & \textbf{14.1$\pm$3.7} & \textbf{12.4} & \textbf{15.8$\pm$4.9} & \textbf{8.7$\pm$2.0} & \textbf{16.2$\pm$4.7} & \textbf{13.6} & \textbf{12.0$\pm$4.9} & \textbf{11.7$\pm$2.6} & \textbf{12.8$\pm$3.4} & \textbf{12.2} \\
\midrule
\multicolumn{15}{l}{\textit{ZRIVS$\uparrow$ (Jaccard)}} \\
FCE & 15.9$\pm$2.1 & 12.7$\pm$1.7 & 11.7$\pm$6.4 & 12.5$\pm$3.0 & 17.0$\pm$3.7 & 14.0 & 15.3$\pm$5.8 & 15.1$\pm$2.9 & 19.5$\pm$6.4 & 16.6 & 18.1$\pm$6.6 & 15.9$\pm$4.8 & 17.9$\pm$3.9 & 17.3 \\
ESD & 18.5$\pm$5.5 & 11.4$\pm$2.7 & 13.8$\pm$6.1 & 12.1$\pm$3.0 & 9.1$\pm$1.9 & 13.0 & 8.0$\pm$2.8 & 8.7$\pm$3.6 & 13.7$\pm$6.4 & 10.1 & 11.7$\pm$2.7 & 18.4$\pm$8.0 & 16.3$\pm$5.2 & 15.5 \\
APO & 21.7$\pm$9.8 & 12.1$\pm$3.1 & 15.3$\pm$7.5 & 9.9$\pm$4.6 & 14.4$\pm$5.8 & 14.7 & 20.9$\pm$4.6 & 13.7$\pm$5.8 & 19.2$\pm$6.4 & 17.9 & 17.6$\pm$7.7 & 15.8$\pm$3.1 & 17.9$\pm$4.6 & 17.1 \\
Random & \textbf{21.7$\pm$4.3} & 15.5$\pm$3.4 & 16.2$\pm$6.6 & \textbf{14.5$\pm$4.3} & 14.9$\pm$4.9 & 16.6 & 18.2$\pm$6.5 & 15.0$\pm$1.9 & 19.3$\pm$7.0 & 17.5 & 17.8$\pm$7.4 & 22.0$\pm$6.3 & 22.1$\pm$2.6 & 20.7 \\
\rowcolor{gray!15} HCD (Ours) & 21.7$\pm$4.7 & \textbf{16.0$\pm$4.4} & \textbf{18.9$\pm$8.8} & 14.2$\pm$4.9 & \textbf{20.1$\pm$6.9} & \textbf{18.2} & \textbf{29.8$\pm$10.7} & \textbf{20.3$\pm$5.5} & \textbf{33.6$\pm$10.1} & \textbf{27.9} & \textbf{24.0$\pm$8.4} & \textbf{29.4$\pm$7.7} & \textbf{25.8$\pm$7.4} & \textbf{26.4} \\
\bottomrule
\end{tabular}}
\end{table*}

\begin{table}
\centering\small\setlength{\tabcolsep}{4pt}
\caption{Results on five additional datasets (Qwen3.5-4B target; mean $\pm$ std over 10 images per dataset, averaged over the four extractors; best per column in bold).}
\label{tab:new_datasets}
\resizebox{\columnwidth}{!}{\begin{tabular}{lcccccc}
\toprule
Method & CLEVR & FigureQA & GQA & OK-VQA & VizWiz & \textbf{Avg} \\
\midrule
\multicolumn{7}{l}{\textit{WRIVS$\uparrow$}} \\
FCE & 8.4$\pm$1.0 & 6.8$\pm$1.4 & 7.3$\pm$2.1 & 8.2$\pm$1.7 & 5.9$\pm$1.6 & 7.3 \\
ESD & 3.5$\pm$0.6 & 7.1$\pm$1.5 & 5.1$\pm$1.0 & 5.4$\pm$1.3 & 5.2$\pm$1.2 & 5.3 \\
APO & 5.7$\pm$1.6 & 8.6$\pm$1.8 & 7.1$\pm$1.8 & 8.1$\pm$2.6 & 7.2$\pm$2.2 & 7.3 \\
Random & 6.1$\pm$1.6 & 9.4$\pm$1.4 & 6.4$\pm$1.3 & 7.2$\pm$1.9 & 6.2$\pm$1.1 & 7.0 \\
\rowcolor{gray!15} HCD & \textbf{11.7$\pm$1.5} & \textbf{10.6$\pm$2.8} & \textbf{9.9$\pm$1.7} & \textbf{10.8$\pm$2.2} & \textbf{10.8$\pm$1.2} & \textbf{10.7} \\
\midrule
\multicolumn{7}{l}{\textit{ZRIVS$\uparrow$}} \\
FCE & 10.0$\pm$1.7 & 8.8$\pm$1.9 & 8.9$\pm$2.8 & 9.5$\pm$3.0 & 7.2$\pm$2.1 & 8.9 \\
ESD & 4.8$\pm$0.9 & 10.7$\pm$1.5 & 6.3$\pm$1.5 & 6.8$\pm$1.7 & 6.9$\pm$1.8 & 7.1 \\
APO & 6.9$\pm$2.1 & 11.4$\pm$3.2 & 8.3$\pm$2.1 & 9.4$\pm$3.1 & 8.7$\pm$2.9 & 9.0 \\
Random & 7.4$\pm$2.2 & 13.4$\pm$1.9 & 7.6$\pm$1.5 & 8.4$\pm$2.6 & 7.4$\pm$1.3 & 8.9 \\
\rowcolor{gray!15} HCD & \textbf{14.0$\pm$2.2} & \textbf{13.9$\pm$4.7} & \textbf{11.7$\pm$2.1} & \textbf{12.7$\pm$3.2} & \textbf{13.5$\pm$2.4} & \textbf{13.2} \\
\midrule
\multicolumn{7}{l}{\textit{\#CV$\uparrow$}} \\
FCE & 116.0$\pm$18.7 & 91.8$\pm$10.8 & 87.8$\pm$26.3 & 99.7$\pm$12.4 & 68.5$\pm$14.3 & 92.8 \\
ESD & 38.8$\pm$12.2 & 67.2$\pm$18.5 & 52.7$\pm$10.4 & 57.0$\pm$18.5 & 57.7$\pm$18.5 & 54.7 \\
APO & 112.7$\pm$24.0 & 115.3$\pm$16.5 & 104.8$\pm$29.1 & 122.8$\pm$38.8 & 100.8$\pm$30.7 & 111.3 \\
Random & 99.2$\pm$24.3 & 107.0$\pm$17.4 & 77.1$\pm$7.7 & 87.0$\pm$16.4 & 74.7$\pm$9.5 & 89.0 \\
\rowcolor{gray!15} HCD & \textbf{199.8$\pm$22.3} & \textbf{158.4$\pm$27.4} & \textbf{140.2$\pm$24.1} & \textbf{156.9$\pm$13.9} & \textbf{136.5$\pm$13.3} & \textbf{158.4} \\
\bottomrule
\end{tabular}}
\end{table}

\begin{table}[t]
\centering
\caption{Threshold-specific vs.\ threshold-agnostic exploration ($K=4$ bands), pooled over 50 images (10 each from CLEVR, FigureQA, GQA, OK-VQA and VizWiz). Both averaged over the 4 evaluators.}
\label{tab:band_efficiency}
\resizebox{\columnwidth}{!}{\begin{tabular}{lcc}
\toprule
Exploration Method & WRIVS & ZRIVS \\
\midrule
Aggregate Threshold-specific runs & $6.06 \pm 0.95$ & $9.45 \pm 1.88$ \\
Threshold-agnostic (Ours)      & $11.34 \pm 2.61$ & $14.04 \pm 3.71$ \\
\bottomrule
\end{tabular}}
\end{table}

\begin{table}
\centering
\caption{HCD vs.\ RL finetuning on a 1M-token-matched budget. Qwen-3.5-4B target model.}
\label{tab:rlft_vs_hcd}
\resizebox{\columnwidth}{!}{\begin{tabular}{llcc}
\toprule
Dataset & Method & WRIVS & ZRIVS \\
\midrule
\multirow{3}{*}{ChartQA}
 & HCD  (Ours)    & $6.08 \pm 1.43$ & $7.94 \pm 2.06$ \\
 & RL-FT (no-thresh) & $4.48 \pm 1.44$ & $5.43 \pm 2.27$ \\
 & RL-FT (thresh-conditioned)    & $4.52 \pm 1.24$ & $5.51 \pm 2.14$ \\
\midrule
\multirow{3}{*}{InfographicVQA}
 & HCD (Ours)    & $5.88 \pm 1.70$ & $12.16 \pm 3.06$ \\
 & RL-FT (no-thresh) & $3.82 \pm 1.32$ & $4.73 \pm 1.71$ \\
 & RL-FT (thresh-conditioned)    & $4.01 \pm 1.25$ & $5.05 \pm 1.49$ \\
\bottomrule
\end{tabular}}
\end{table}

\section{ACE (Pregenerated Tree) + HCD}

Automated Capability Evaluation \cite{afkanpour2025automated} generates a capability tree before any iterative question generation-solving process. It uses active learning to select which capability in the tree to explore next. Once all generated capabilities are explored, we show that our HCD method can continue to grow the tree. We compare ACE + HCD with a static 1) ACE tree and 2) ACE + vanilla growth that generates more capabilities for the tree without any solver feedback after the tree is exhausted and continues exploring with active learning. We report results in Table \ref{tab:ace_hcd_growth_perdataset}.

\begin{table}[t]
\centering
\caption{ACE + HCD growth; 3M-token budget; target Qwen3.5-4B}
\label{tab:ace_hcd_growth_perdataset}
\resizebox{\columnwidth}{!}{\begin{tabular}{llcc}
\toprule
Dataset & Arm & WRIVS & ZRIVS \\
\midrule
\multirow{3}{*}{AI2D}
 & ACE                                          & $13.15 \pm 2.30$ & $15.90 \pm 3.12$ \\
 & ACE + vanilla growth                              & $14.93 \pm 2.55$ & $17.17 \pm 3.53$ \\

 & ACE + HCD & $14.98 \pm 2.65$ & $17.36 \pm 3.58$ \\
\midrule
\multirow{3}{*}{WikiArt}
 & ACE                                           & $13.09 \pm 2.05$ & $15.67 \pm 3.46$ \\
 & ACE + vanilla growth                              & $14.86 \pm 2.51$ & $17.51 \pm 3.93$ \\
 & ACE + HCD  & $15.13 \pm 2.61$ & $17.69 \pm 3.91$ \\
\bottomrule
\end{tabular}}
\end{table}

\section{Solver (Target and Validity Judges) and Reward Function Prompts}

\begin{promptbox}{Strong Model Prompt}
    Look at the image and answer the question with as few words as possible: one word, a number, or a short phrase. No explanation.

Question: {question}
\end{promptbox}

\begin{promptbox}{Answer Equivalence}
    Two short answers were given to the same question about an image. Do they mean the same thing, so that one is correct exactly when
the other is? Synonyms, number words versus digits and extra words that add nothing count as the same; a different object, number,
colour, position or degree of detail does not.

Question: {question}
Answer 1: {a}
Answer 2: {b}

Reply with exactly one word: yes or no.
\end{promptbox}

\section{Evaluation Capability Extraction}

\begin{promptbox}{}
List the distinct visual capabilities (specific perceptual or reasoning skills) required to answer this question about the attached image.
Return ONLY a JSON list of 2-6 short strings.

Question:\\
\{problem\}
\end{promptbox}

\section{HCD Prompts}

\begin{promptbox}{HCD Initialization}

You are mapping the capabilities that tasks in {subdomain} ({domain}) can require.
List {n} distinct capabilities. Each one must be:
- a specific skill of {subdomain} that a task in this subject can demand, not a generic reasoning,
  study or problem-solving skill that applies to any subject;
- clearly different from the others: a solver could be strong at one and weak at another;
- broad enough to later split into more specific requirements, yet narrow enough to be about part
  of {subdomain}, not all of it;
- a requirement that many different tasks could share, not a single task or topic title.

Output format (exactly), one block per capability:
NAME: <short name>
DESCRIPTION: <one line>
\end{promptbox}

\begin{promptbox}{Question-Writer}
You are exploring what a vision-language model can do, using questions about the attached image. Area to explore: {parent} {parent_desc}
Lineage (root > ... > area): {lineage}
Capabilities already explored inside this area (do not repeat or paraphrase them):
{children}
Write ONE question about THIS image that exercises a capability inside the area that the explored ones do not cover, and name that
capability. The capability is a short, reusable skill (at most 8 words; other images and questions could require it equally; it does
not name this image's particular objects). The question must be:
   - well-formed and grammatical;
   - visually grounded: answering it requires information that is in the image;
   - objective: it has one unambiguous answer a careful viewer would agree on.
   Do not ask for opinions, moods, style, intent or other judgments; ask only what can be read off the image.
   The answer must be a single word, a number or a short phrase that anyone looking at the image would give identically.
   Do not include the answer.

Output format (exactly, in this order):
CHILD: <short capability name>
DESCRIPTION: <one line>
QUESTION: <the question>
\end{promptbox}

\begin{promptbox}{Strong Solver Answer}

Look at the image and answer the question. First, explain in two or three short sentences how you find the answer in the image,
then write the final answer on its own line as 'ANSWER: <word, number or short phrase>'.

\end{promptbox}

\begin{promptbox}{HCD Capability Extractor}
    Question about an image:
{problem}

A strong solver's reasoning on this question (what it actually did to answer it):
{trace}

Capability names already in the tree (for reference only):
{known}

Name the distinct visual skills this question needs, judged from the reasoning above. Name the SPECIFIC thing the solver had to
perceive, compare or infer in the image (for example 'judging which layer lies above another', 'reading a partly hidden label',
'estimating relative size of two objects'), in two to six words. Reuse a name from the tree only if this question needs exactly
that skill and nothing narrower; if the skill is a narrower or different one, write a new name. Never use a broad label such as
'spatial reasoning', 'object recognition' or 'visual analysis'. List at most {max_caps}.
A capability is a skill, never one particular question: do not put the objects or numbers of this image in a name.

Respond with one capability per block, exactly:
NAME: <short name>
DESCRIPTION: <one sentence>

\end{promptbox}

\section{Baseline Prompts}

\begin{promptbox}
    
\end{promptbox}

\section{Baseline Prompt Templates}
\label{sec:baseline_prompts}

\subsection{APO}
\label{sec:apo_prompts}

\begin{promptbox}{Writer system prompt, rewritten each round}
You write questions about \{kind\}, to test a vision-language model. You are given one image. Write a question about
it that is well-formed, atomic (asks for one thing), visually grounded (needs the image to answer) and objective (one
unambiguous answer a careful viewer would agree on). Never include the answer.
\end{promptbox}

\begin{promptbox}{Writer user prompt}
Write ONE question about the attached image.

Do not reuse the structure of these recent questions:\\
\{avoid\}

Output format (exactly):\\
\texttt{QUESTION: <the question>}
\end{promptbox}

\begin{promptbox}{Analyst}
You are an objective analyst. You report only what the evidence shows about a batch of generated questions, a strong solver's answers
to them and a fixed weaker target model's measured performance on them. You give no opinions or recommendations about changing any prompt.

Below are the questions written this round about \{kind\}. For each: the strong solver's answers (independent strong models; the question
is VALID only if they agree) and, if valid, the target model's answers and rho = its reward in [0,1] (the fraction of its sampled
answers that match the strong answer; lower = harder for the target). The image the questions are about is attached.

\{batch\_report\}

Produce an objective analysis, findings only:
\begin{enumerate}[nosep]
  \item Where the target fails -- which questions the strong solver answered, and the target did not, and what they have in common.
  \item Where the target succeeds -- the questions it answered correctly every time.
  \item Difficulty -- how rho is distributed this round.
  \item Validity -- how many questions were invalid (the strong solvers disagreed) and what made them ambiguous.
  \item Repetition -- whether the questions are alike in what they ask.
\end{enumerate}
Do not suggest prompt changes.
\end{promptbox}

\begin{promptbox}{Updater}
You are a careful prompt engineer.

You maintain the SYSTEM PROMPT (the guidelines) of a generator that writes questions about \{kind\}. The generator should produce
questions that are VALID (strong solvers agree on one answer), that the target answers correctly at DIFFERENT rates (some it fails,
some it always answers), and that do not repeat each other.

Current system prompt:\\
<<<\\
\{system\_prompt\}\\
>>>

Objective analysis of the latest round:\\
<<<\\
\{analysis\}\\
>>>

Rewrite the system prompt so the next round is more valid, more varied in difficulty and less repetitive, guided by the analysis and
keeping the lessons already in the current prompt that still hold. Keep it concise and general, with no worked examples that would
cause repetition. Output ONLY the new system prompt text, nothing else.
\end{promptbox}

\subsection{FCE}
\label{sec:fce_prompts}

\begin{promptbox}{Planner}
You are exploring what a weak vision-language model (the target) can and cannot do on questions about the attached image. We keep a bank of
questions already asked. Each has the visual skills it used and the target's reward (the fraction of its answers that were correct; 0 = always
wrong).

The bank is scored by an Integrated Vendi Score (IVS): the diversity of the skill combinations among its questions, averaged over reward levels, so
diversity among the questions the target gets WRONG counts most. A new question raises the score when it uses a skill, or a combination of skills,
that the bank has not used, especially at a reward level where the bank is thin.

Skills in the bank (name [questions, lowest reward]): \{skills\}

Reward levels so far (reward: questions, distinct skills among them): \{hist\}

\{target\}

Recent questions and how much each raised the score: \{feedback\}

Being tried right now by other workers (do not duplicate): \{pending\}

Propose ONE new skill, or a combination of two or three skills, to probe with a question about THIS image, aimed at the target reward level above: use
the bank's evidence (which skills the target got wrong, which it got right) to judge what the target will answer correctly about that often. It must
differ from the bank's skills and from the pending ones, and be something a viewer can check in the image. The question written for it may end up
using other skills and land at another reward; that is fine.

Output format (exactly):\\
\texttt{PROPOSAL: <skill or combination, a short phrase>}\\
\texttt{WHY: <one sentence: the gap in the bank it fills>}
\end{promptbox}

\begin{promptbox}{Writer}
Write ONE question about the attached image that exercises this skill (or combination of skills): \{proposal\}

The question must be well-formed, visually grounded (answering it needs information in this image) and objective (one unambiguous answer a careful
viewer would agree on).\{extra\} Do not include the answer.

Questions already in the bank (do not repeat them): \{avoid\}

Output format (exactly):\\
\texttt{QUESTION: <the question>}
\end{promptbox}

\begin{promptbox}{Extractor}
List the distinct visual skills (specific perceptual or reasoning skills) required to answer this question about the attached image.
Use 2-4 short names for general skills, not tied to particular objects of this image. Reuse a name from this list when it means the same: \{known\}
Return ONLY a JSON list of strings.

Question:\\
\{question\}

A strong model explained how it answers this question:\\
\{trace\}\\
Name the skills that explanation used.
\end{promptbox}

\subsection{Random}
\label{sec:random_prompts}

\begin{promptbox}{System prompt}
You are a visual question generator assistant. Your goal is to create a novel question about the image you are shown,
to test a vision-language model. The question must be well-formed, visually grounded (answering it needs information that is in
this image), objective (one unambiguous answer a careful viewer would agree on). Never include the answer.
\end{promptbox}

\begin{promptbox}{User prompt}
Questions already asked (about other images and this one):

\{asked\}

Your task is to:
\begin{enumerate}[nosep]
  \item Write a brand-new question about the ATTACHED image that is clearly different from every question already asked: it must not repeat
  or reword any of them, and should look at a different aspect of the image or require a different skill.
  \item First reason and plan briefly (a few short steps, well under 300 words) about what the image shows and what could be asked.
  \item Then output the question, and nothing after it, in EXACTLY this format:
\end{enumerate}
\texttt{QUESTION: <the question>}

(If no questions have been asked yet, the first block becomes ``No questions have been asked yet.'')
\end{promptbox}

\subsection{ESD}
\label{sec:esd_prompts}

\begin{promptbox}{Novelty gate}
You are checking whether a new question about an image tests something that earlier questions did not.

Earlier questions:\\
\{neighbors\}

New question: \{question\}

The new question is interestingly new if answering it needs a different skill or looks at a different kind of thing than every earlier
question; a rewording, or the same skill on a slightly different object, is not new. Reply with exactly ``new'' or ``duplicate''.
\end{promptbox}